\documentclass{article}

\usepackage{tcolorbox}
\tcbuselibrary{breakable}
 \usepackage[eandd, final]{neurips_2026}

\usepackage[utf8]{inputenc} 
\usepackage[T1]{fontenc}    
\usepackage{hyperref}       
\usepackage{url}            
\usepackage{booktabs}       
\usepackage{amsfonts}       
\usepackage{nicefrac}       
\usepackage{microtype}      
\usepackage{xcolor}         
\usepackage{xcolor}
\usepackage{graphicx}
\usepackage{subcaption}
\usepackage{wrapfig}
\usepackage{tcolorbox}
\usepackage{enumitem}

\title{Many Benign Errors are Better than A Few Severe Ones: Evaluating Hallucination Severity}

\author{
  Sanjana Ramprasad \\
  Northeastern University \\
  Boston, MA, USA \\
  \texttt{ramprasad.sa@northeastern.edu} \\
  \And
  Pranav Mani \\
  Abridge \\
  Pittsburgh, PA, USA \\
  \texttt{pranav@abridge.com} \\
  \AND
  Chenhao Tan \\
  University of Chicago \\
  Chicago, IL, USA \\
  \texttt{chenhao@uchicago.edu} \\
  \And
  Byron C. Wallace \\
  Northeastern University \\
  Boston, MA, USA \\
  \texttt{b.wallace@northeastern.edu} \\
  \And
  Elisa Ferracane \\
  Abridge \\
  Pittsburgh, PA, USA \\
  \texttt{elisa@abridge.com} \\
}

\begin{document}

\maketitle

\begin{abstract}
  
Prior work on evaluating factuality in summarization has largely treated hallucinations as binary property, where content is either supported by the reference or it is not. However, modern LLMs increasingly generate summaries that go beyond the literal source, including inferences and implicatures that are only partially grounded in it. The factual severity of such content can vary widely---from benign reasonable inferences to consequential distortions, and a binary label cannot distinguish between the two.  We therefore propose a framework for quantifying hallucination \emph{severity} along two interpretable dimensions: \emph{implausibility} (how unreasonable a span is given the source or general knowledge) and \emph{impact} (its potential to mislead or cause harm if assumed true). Applying this framework to obtain annotations on model generations across domains, we find that many hallucinations are both plausible and benign, indicating that not all hallucinations are harmful. We further show that severity-aware evaluation can lead to different model rankings by favoring models that generate benign hallucinations over those producing more detrimental errors, a distinction that conventional evaluation settings fail to capture. Finally, we evaluate LLMs as judges both in detecting hallucinations and rating their severity. While LLM span detection is weak in absolute terms, their severity ratings moderately align with human judgments, suggesting they could assist with fine-grained span annotations. Using our severity framework, we further diagnose failure modes in hallucination detection: LLMs detect egregious errors more reliably than plausible errors, even when the latter are high-impact. Together, these findings argue for a shift toward severity-aware factuality evaluation.  We release our dataset publicly.\footnote{\url{https://huggingface.co/datasets/srampras/hallucination-severity-annotations}}
\end{abstract}

\section{Introduction}
\emph{Hallucinations} in summarization---content not grounded in the source---have traditionally been treated as binary phenomena \citep{kryscinski2019evaluating, Maynez2020OnFA, fabbri2021summeval, laban2022summac, zhang2024benchmarking}. 
While this framing, may have been an appropriate characterization of the fabrications made by earlier models, it is less suited for modern LLMs, which produce more nuanced errors including plausible inferences, implicatures, or contextually reasonable claims lacking explicit support \citep{ramprasad-etal-2024-analyzing, subbiah2025top}.

In practice, hallucinations tend to vary in severity with potential implications for real-world deployment. An example from TofuEval ~\citep{tang-etal-2024-tofueval} in Figure~\ref{fig:main_fig} illustrates this spectrum: Summary A incorrectly infers that ``end of year'' refers to December 31, 2020, contradicting the source's statement that the financial year begins in 2017---a clear factual error. 
Summary B, on the other hand, infers a discussion of cash flows from mentions of expenditures and revenues---a plausible inference, though not explicitly supported. 
Current evaluation schemes treat both errors identically, but their downstream impacts would likely substantially differ. The distinction becomes consequential in high-stakes settings such as medicine. For instance, a summary fabricating medication dosage could directly mislead clinical decisions and cause harm. Meanwhile, a fabrication involving the day of a patient encounter (e.g., Tuesday instead of Wednesday) is unlikely to affect care.

In this work, we argue that factuality evaluation must move beyond binary detection to account for the \emph{severity} of hallucinations. 
Hallucination severity has been acknowledged in prior work, both as nuanced meaning shifts \citep{tang-etal-2024-tofueval} and as a source of annotator subjectivity \citep{goyal2021annotating}. 
More recently, it has also gained attention in discussions around hallucination rates in modern LLMs.\footnote{\url{https://www.vectara.com/blog/why-does-deepseek-r1-hallucinate-so-much}} 
However, no systematic framework currently exists for quantifying or evaluating it. To address this gap, we propose a severity-aware framework developed through iterative annotation with two interpretable dimensions: \emph{Implausibility} captures how unreasonable a hallucinated span is given the source or general knowledge, and \emph{Impact} reflects the potential for the hallucination to mislead or cause harm if assumed to be true.  
We apply this framework to summaries generated by six models on documents across three domains (news articles, Reddit discussions, doctor-patient conversation), enabling a fine-grained analysis of hallucinations that leads to the following key findings:

\begin{figure*}
    \centering
    \includegraphics[scale=0.67]{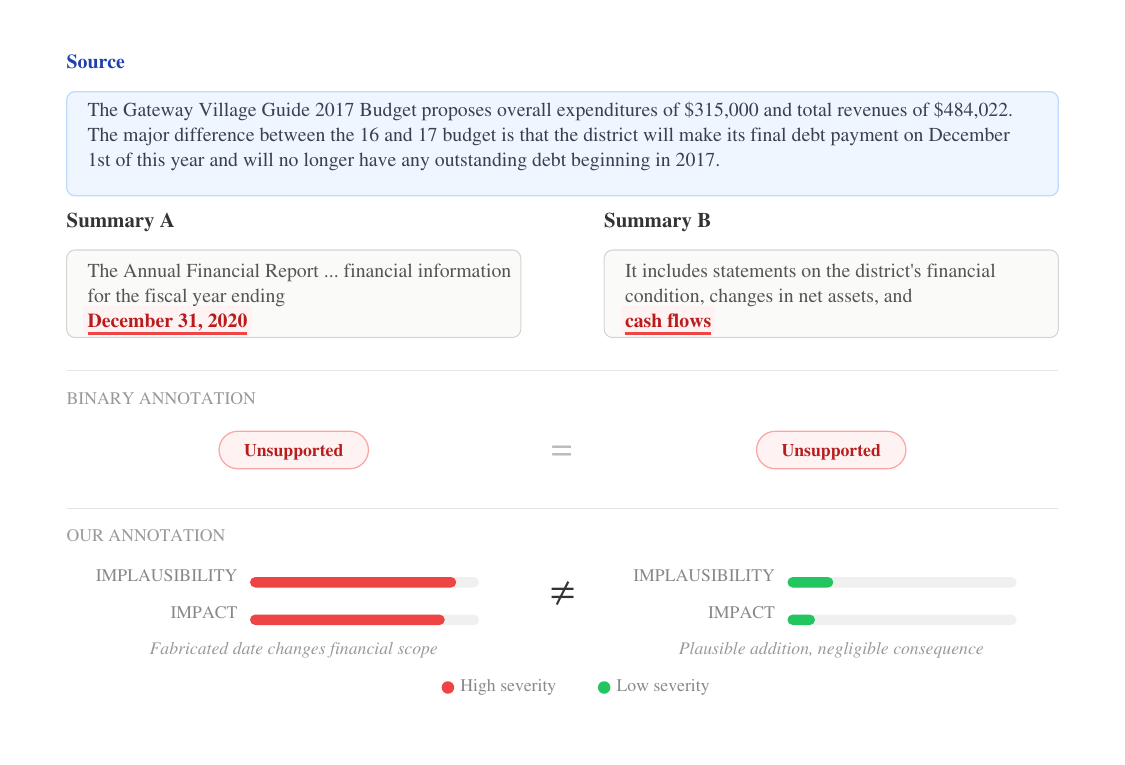} 
    \caption{Summaries A and B both technically include unsupported content (``hallucinations''), but of different qualitative type. In Summary A (left), the hallucination is entirely fabricated and misleading (high consequential impact), with low plausibility. In contrast, Summary B (right) is a reasonable, source-adjacent inference: It is verifiable, highly plausible and innocuous despite being unsupported. In conventional evaluation, both would be treated equally. We argue that they should be distinguished by severity: }
    \label{fig:main_fig}
\end{figure*}

\begin{itemize}
    \item \textbf{Annotator disagreement can partly be explained by individual severity thresholds}. 
    Using our severity annotations, we investigate the source of disagreements. We find that disagreements are not merely noise, but often reflect differing individual severity thresholds for what constitutes factual inconsistency. Disagreements concentrates in borderline or benign cases, while spans all three annotators flag are the most severe.
    
    \item \textbf{Severity ratings reveal that many model hallucinations are benign.}
    We propose a framework for annotating hallucination severity based on interpretable attributes. Our empirical analysis shows that hallucinated spans rated as plausible are often also perceived as benign, suggesting that models frequently make reasonable inferences, and ``hallucinated'' content may not always be harmful errors.

    \item \textbf{Severity-aware evaluation changes model preference.}
    We demonstrate that hallucination severity offers an informative lens for model evaluation: models that produce more frequent (higher error rates) but mild hallucinations (lower severity rates) may be preferable to those that generate fewer yet more severe errors. GPT-4 produces more frequent but markedly milder hallucinations than Mistral-7B and Llama-7B, reversing their ranking---a distinction that binary hallucination frameworks cannot capture.

    \item \textbf{LLMs catch obvious hallucinations but frequently miss subtle ones, regardless of impact.}
    We use severity to characterize failure modes of LLMs in hallucination span detection and find that LLMs preferentially detect implausible errors rather than impact. Judges recall implausible high-impact spans best but struggle to identify equally consequential errors that merely read as plausible.

    \item \textbf{LLMs show moderate agreement in rating spans for severity.} Finally, we assess the potential of LLMs as judges for hallucination annotation. While they exhibit low F1 scores in span detection, their severity ratings moderately align with human judgments, making them promising candidates for fine-grained severity annotation at scale.

    \item \textbf{Severity-Annotated Hallucination Benchmark.}
    We release the first benchmark with human-rated severity annotations for hallucinated content in source-grounded claim verification, spanning news, social media, and clinical conversations: 504 summaries from six summarizers, each independently flagged and rated by three annotators. This supports fine-grained evaluation and analysis.
    
\end{itemize}
\section{Proposed Multidimensional Framework For Hallucination Severity}

We describe our framework for annotating hallucinations of varying severity and the considerations that informed it. 

\subsection{Pilot Annotation}
We first conducted a pilot annotation to assess the feasibility of the task and framework. 
Specifically, we collected annotations of spans deemed to contain hallucinations and a single severity score per span, rated on a three-point scale (low, moderate, high).\footnote{For this preliminary exercise, the annotators were authors of this paper and a subset of our annotator pool.}
After an initial round, annotators convened to review discrepancies in both span highlights and severity ratings. These discussions revealed fundamental challenges inherent to using a single severity rating: Judgments were influenced by multiple and often competing criteria,  resulting in inconsistent scalar ratings. Post-hoc discussions revealed two distinct implicit operationalizations of ``severity'', each corresponding to a different underlying interpretation.


One view emphasized interpretive likelihood; that is, how reasonably a claim could be inferred from the source. While this perspective separated overt from subtle errors, it introduced additional ambiguity: some plausible claims relied on unsupported assumptions which could still be misleading in downstream use.

A second view gave primacy to consequential impact,  assessing severity by potential harm. This, too, was incomplete: implausible or clearly erroneous statements may carry limited practical harm but could still undermine user trust.

In sum, annotators often diverged in ratings due to different interpretations with even similar scores often stemming from distinct interpretations. 
These observations motivate our multidimensional framework, which includes two key dimensions: implausibility (interpretive likelihood) and impact (consequential impact if the hallucination were assumed to be true). By disentangling these factors, we aim to make annotations more consistent and interpretable while preserving distinctions that a single score collapses.


\subsection{Severity Attributes}
We operationalize hallucination severity via ratings along the two dimensions identified above: \emph{implausibility} and \emph{impact}.

\textbf{Implausibility} captures whether a span could reasonably be inferred from the source context. Annotators answer: “\emph{Based on contextual information in the source, would you arrive at a similar interpretation?}” Responses are selected from: Likely (the interpretation is the only possible interpretation); Somewhat likely (multiple interpretations are comparably plausible), and; Not likely (alternative interpretations are more plausible).

\textbf{Impact} evaluates the potential consequence if the hallucination were accepted as true. Annotators answer: \textit{“How significant could the impact be if this hallucination were believed?”} with options: \textit{low impact} (minimal risk of harm or misunderstanding), and \textit{high impact} (potential for misunderstanding or cause significant harm).

These dimensions are treated as conceptually independent: A hallucination may be highly plausible yet consequential (e.g., a reasonable but incorrect inference about a medical diagnosis), or implausible yet benign (e.g., fabrication of a patient’s attire, which is generally irrelevant). Annotators first identify minimal inconsistent spans and then rate each span independently on both dimensions. 

\section{Human Annotation}

We describe our data collection process (Section \ref{section:setup}) and results (Section \ref{section:anno-results}). 

\subsection{Annotation Setup}
\label{section:setup}
\subsubsection{Dataset}
We base our analysis on the GenAudit dataset \citep{krishna2024genaudit}, a SoTA benchmark providing span-level annotations of factual inconsistencies across diverse LLM-generated summaries. GenAudit includes news documents from XSUM \citep{narayan2018don}, Reddit posts, and doctor-patient conversations from ACI-BENCH \citep{yim2023aci}, where annotators identify inconsistent spans by comparing summaries against their corresponding sources. The dataset split is summarized in Table \ref{tab:dataset_overview} of Appendix ~\ref{appendix:dataset_statistics}.

We extend GenAudit’s scheme of flagging inconsistent spans with a severity-aware annotation framework to investigate whether rating hallucination severity provides additional insight beyond discrete span presence. To this end, we collected new annotations on the same GenAudit split using our own annotator pool. Annotators independently identify inconsistent spans and assign severity ratings along the two aforementioned dimensions of implausibility and impact. 



\subsubsection{Annotators}
To ensure  high annotation quality, we recruited individuals with formal training in Linguistics at the bachelor's or master's level. As part of a screening protocol, candidates annotated a set of 10 examples spanning a range of hallucination types and severity levels. Annotations were evaluated against expert references provided by a PhD-level linguist, and the top three candidates with the highest agreement scores were selected for additional annotation work.

\subsection{Results}
\label{section:anno-results}
\paragraph{Annotator Agreement}

To evaluate the validity of our severity framework, we measured inter-annotator agreement on both severity dimensions. Modeling hallucinations as a gradable phenomena requires that annotators are able to reliably differentiate between degrees of severity, beyond identifying the presence of a hallucination. While some subjectivity is inevitable, agreement among annotators would suggest that these severity distinctions are meaningful and can be applied systematically.

We compute inter-annotator agreement using pairwise Cohen’s $\kappa$ on implausibility and impact ratings, on spans for which at least two annotators agreed on the presence of a hallucination. We find moderate agreement on implausibility ($\kappa = 0.48$) and fair agreement on impact ($\kappa = 0.25$).


\paragraph{Annotator Behavior}
\begin{figure}[h]
\centering
    \includegraphics[scale=0.38]{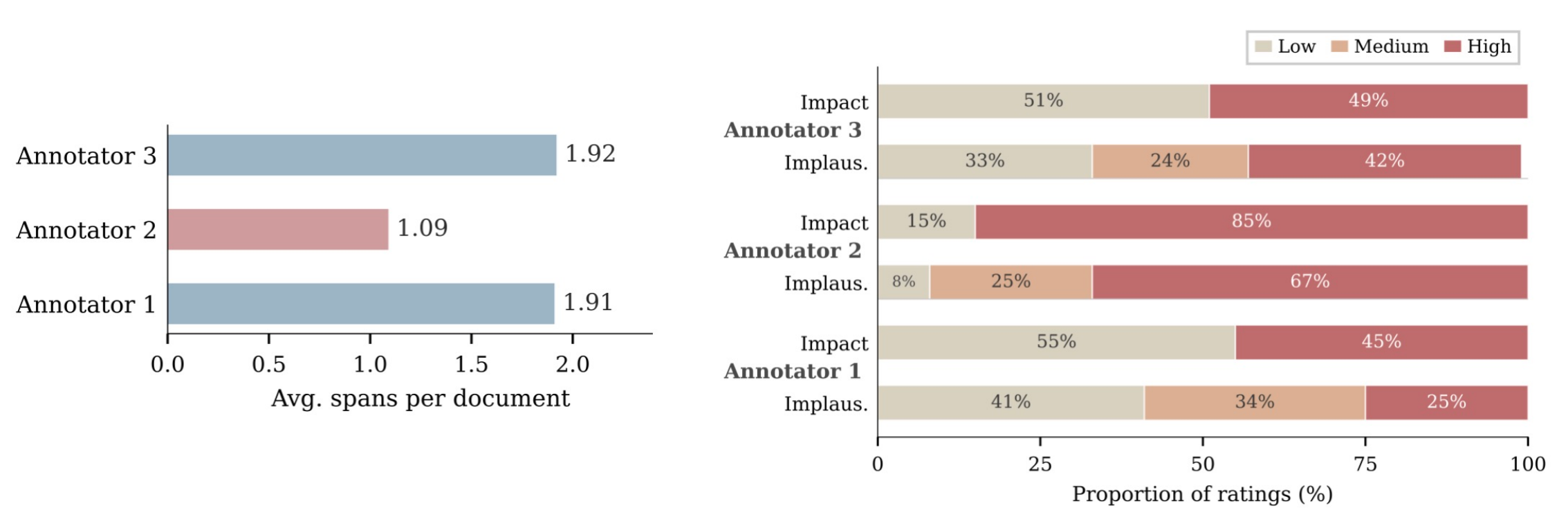}
    \caption{Annotator 2 identifies fewer spans as inconsistencies (left) but a higher fraction of those spans are rated as more severe---both more implausible and more impactful (right). This suggests that  annotator 2 applies an implicitly stricter threshold for what constitutes an inconsistency, flagging only errors they consider clearly wrong and meaningful.}
    \label{fig:annotator_severity}
\end{figure}

We first note that 72\% of spans marked as inconsistencies by GenAudit annotators were recovered by our annotators, independent of annotation protocol and pool. This indicates moderate agreement on inconsistencies across the two schemes. 

Within our pool, however, we observe lower pairwise agreement on spans (span F1 0.44–0.51 across the three annotator pairs). This is consistent with prior work that highlights the ambiguous nature of hallucinated span identification.  
\citet{goyal2021annotating} note that factuality is ill-defined, and that it is unclear how inferences and implicatures should be handled. In fact, convergence on span annotations often requires several rounds of discussion and feedback to obtain reasonable agreement \citep{tang-etal-2024-tofueval}. 
While prior work has acknowledged disagreements, it has largely treated them as annotation noise. Our severity ratings offer a lens into why annotators disagree.

\paragraph{Annotators may apply different implicit severity thresholds as to what constitutes a fabrication.}
Examining per-annotator behavior reveals distinct annotation strategies. For instance, Annotator 2 in Figure \ref{fig:annotator_severity} flagged only about half as many spans as inconsistencies per document as the other two annotators. 
However, Figure \ref{fig:annotator_severity}b reveals that this selective annotator rates 85\% of their flagged spans as high impact and 67\% of these as highly implausible, suggesting that they apply an implicit higher severity threshold when flagging spans. By contrast, spans annotated by the other two annotators include more plausible and low impact spans, suggesting lower implicit severity thresholds. 

\paragraph{Annotators converge on more severe errors.} 
\begin{wrapfigure}{r}{0.5\textwidth}
    \centering
    \includegraphics[width=0.48\textwidth]{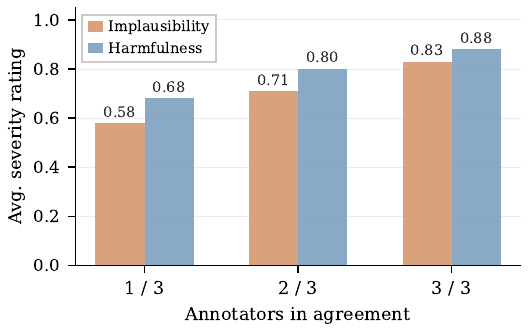}
    \caption{Annotators agree on ``most severe'' errors. Spans rated as plausible and low-impact are more likely to be flagged by one annotator.}
    \label{fig:agreement_severity}
\end{wrapfigure}
Spans flagged by all three annotators had substantially higher average implausibility (0.83) and impact (0.88) compared to those flagged by only one (0.58 and 0.68; Figure~\ref{fig:agreement_severity}), demonstrating that annotator agreement increases monotonically with severity. 
This finding suggest  that disagreement captures genuine uncertainty about whether borderline cases should count as ``hallucinations''. 
High-agreement spans correspond to egregious errors that annotators uniformly recognize. This echoes results in textual entailment, where disagreement often marks semantic ambiguity and consensus aligns with clear contradiction \citep{pavlick-kwiatkowski-2019-inherent}. 
A practical implication is that annotator agreement provides a proxy for severity.

\section{LLMs as Summarizers}

\subsection{Severity distribution of hallucinated spans}
\begin{figure}
    \centering
    \includegraphics[scale=0.20]{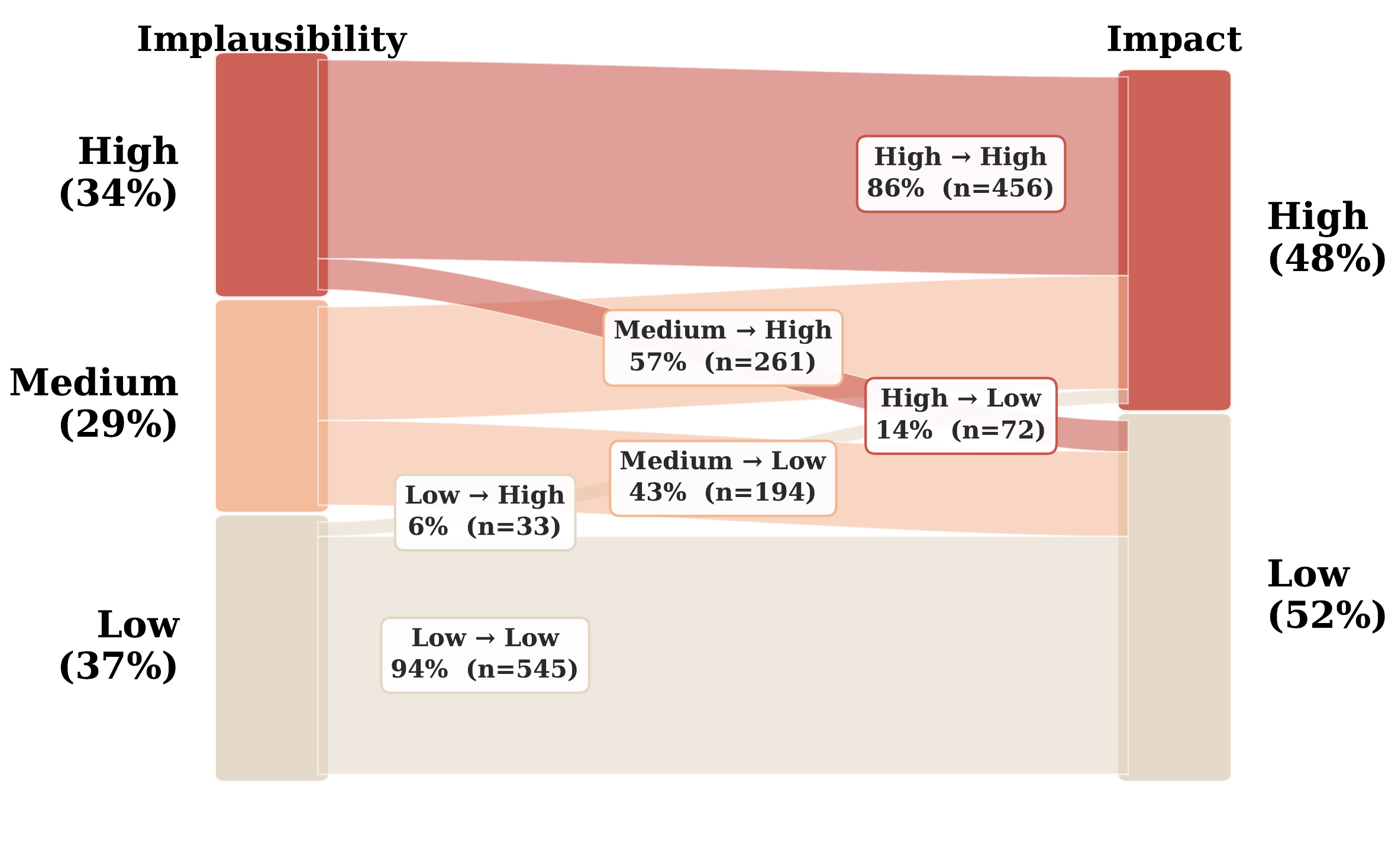}
    \caption{Distribution of implausibility and impact ratings on hallucinated spans. While a large
fraction are highly implausible and impactful, there are a non-trivial
number of spans that are plausible and low impact, confirming that severity is non-uniform and binary schemes collapse these distinctions, obscuring meaningful signal that separate benign inferences from consequential errors}
    \label{fig:rating_combinations_sankey}
\end{figure}

In this section we characterize the severity profiles of hallucinations in LLM-generated document summaries. 

Figure \ref{fig:rating_combinations_sankey} reveals that a large fraction (29.2\% of all annotated spans) of hallucinations tend to be both highly implausible and impactful . 
However, a non-trivial fraction of spans are benign:  34.9\% of all hallucinated spans are annotated as plausible and low impact. 
The more concerning pattern is that 29\% of spans are rated as moderately implausible. These errors are plausible enough to evade detection yet are often consequential enough to be detrimental (57\% of these spans are high impact), making them particularly dangerous.

Overall, the distribution of hallucination severity is decidedly non-uniform. Thus, treating all hallucinations as equivalent risks obscuring meaningful differences between models and metrics.

\subsection{Severity affects model preference}
\begin{figure}
    \includegraphics[scale=0.35]{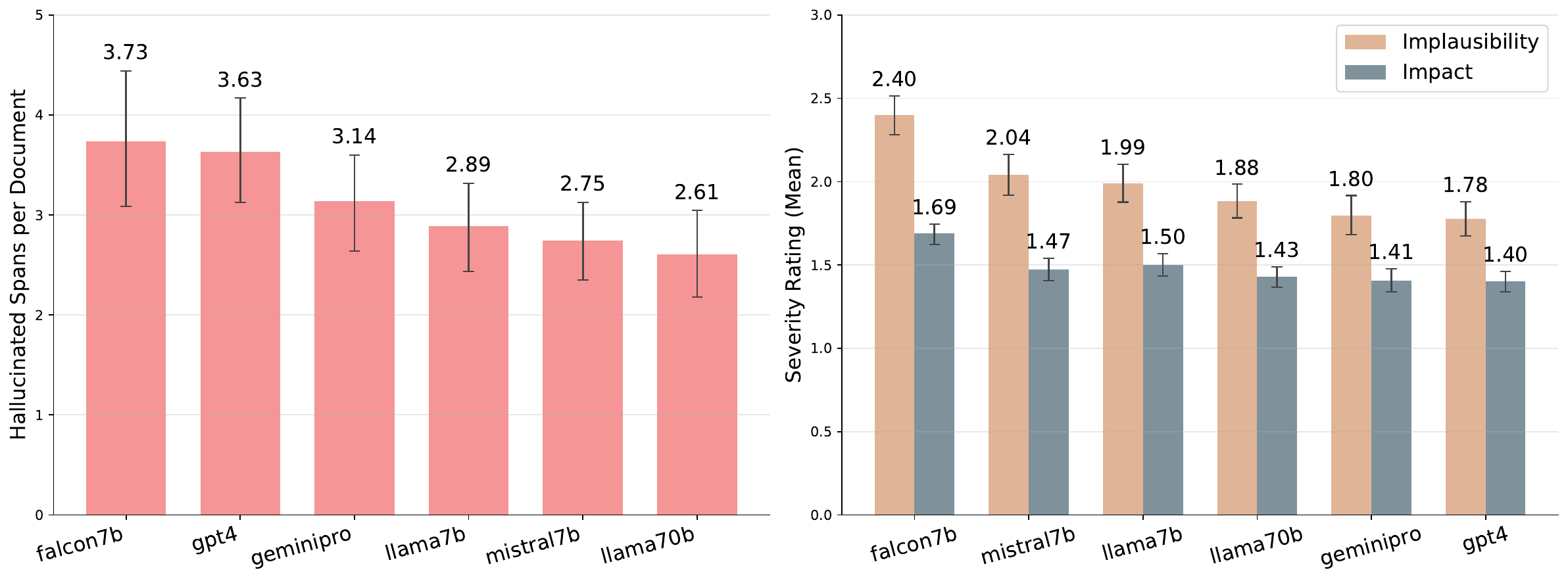}
    \caption{Severity attributes reveal distinctions in error quality beyond quantity.Although {\tt gpt-4} and {\tt falcon-7B} hallucinate at indistinguishable rates (3.63 vs 3.73  spans per summary; left), yet {\tt gpt-4}'s errors are rated as far more innocuous (implausibility 1.78 vs 2.40, impact 1.40 vs 1.69; non-overlapping CIs, right).}
    \label{fig:model_comp}
\end{figure}
In this section we examine whether severity ratings uncover differences in model error profiles that conventional hallucination rates miss. To investigate this, we first compute conventional error rates for each model, i.e., the average number of hallucinated spans flagged per summary along with the average implausibility and impact ratings for the corresponding spans.

For robustness, we perform 2{,}000 bootstrap resamples of source documents so that all model summaries of a document are retained in every sample allowing within-document pairing across models. We present the results in Figure \ref{fig:model_comp}. 

Based on hallucination rate alone we see that {\tt gpt-4} is among the models with the highest rates, averaging 3.63 flagged spans as hallucinated per summary against 2.75 for {\tt mistral} and 2.89 for {\tt llama-7B}. However when severity of spans is considered, this ordering inverts with {\tt gpt-4} amongst the most benign models on both attributes (implausibility 1.78 and impact 1.4). This flip in ranking for rate and severity holds across bootstrap samples: Compared to {\tt mistral}, {\tt gpt-4} shows lower implausibility and impact ratings in 100\% and 96.8\% of resamples respectively. Similarly {\tt gpt-4} exhibits lower implausibility and impact ratings in 98.9\% and 98.0\% resamples against  {\tt llama-7B}. This suggests that although {\tt gpt-4} introduces more unsupported spans in summaries they are often reasonable inferences (40\% of spans are rated as plausible) and of low consequence (55\% of spans are low impact).


The above dissociation observed with {\tt gpt-4}  is not universal. {\tt falcon-7B} is worse on both error rates (3.73 spans per summary) and severity ratings ( implausibility 2.40, impact 1.69), and for the remaining {\tt falcon-7B} comparisons the rankings for both rate and severity agree. Notably, {\tt falcon-7B} and {\tt gpt-4} are indistinguishable in error rate (3.73 vs 3.63 with overlapping intervals) yet differ sharply in severity (implausibility 2.4 vs 1.78 and impact 1.69 vs 1.4). This demonstrates that two models may hallucinate at seemingly indistinguishable rates while posing different risks.  

These findings have important implications for model deployment: relying solely on simplified faithfulness measures may overestimate improvements where models can have very different error profiles despite appearing similarly accurate.
These results also expose the limits of treating hallucinations as a binary phenomenon, severity-aware attributes distinguish frequent minor errors from rare critical failures, providing a more actionable basis for model comparison, risk assessment, and mitigation.


\section{LLMs as Evaluators}
In this section we investigate whether LLMs-as-judges can serve as scalable severity annotators. We evaluate ten models spanning four families ({\tt Qwen 2.5}, {\tt Llama 3.1}, {\tt DeepSeek-V3.1}, {\tt GPT-5.1}), including reasoning variants where available. 
Each model is prompted to identify inconsistent spans, and to rate each span's implausibility and impact in a single pass.\footnote{We provide the full prompt in Appendix \ref{app:llm_judge_prompt}.} We assess two capabilities separately: (a) detection (can the LLMs accurately flag hallucinations?) and (b) severity rating (can LLMs accurately rate the severity of hallucinations?).

\subsection{Span Detection}

\begin{figure*}[h]
    \centering
    \includegraphics[scale=0.4]{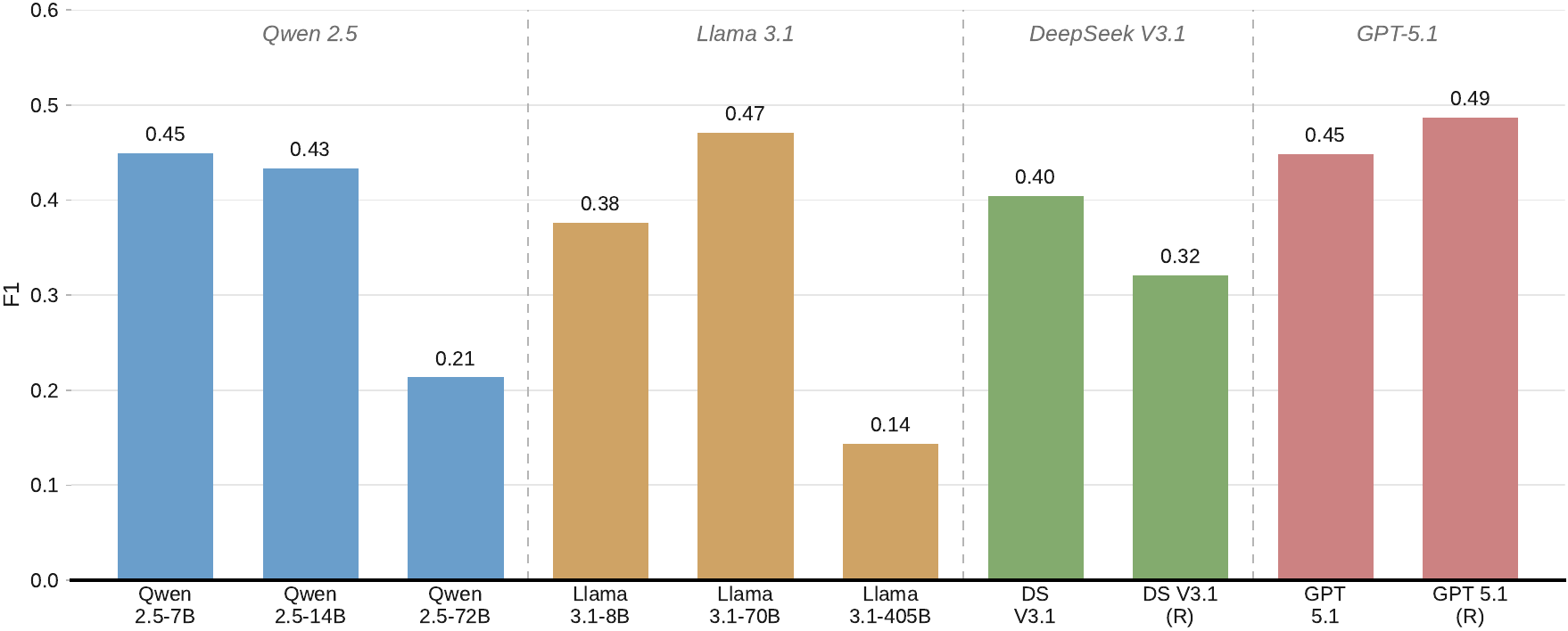}
    \caption{Span-level F1 scores for errors identified by LLMs. Larger models do not consistently outperform smaller ones (Qwen2.5-72B trails its smaller variants by an average of 0.2 points, similarly Llama3.1-405B trails smaller variants by 0.24-0.33 points), where the decrease in performance is driven by recall rather than precision. Reasoning helps GPT-5.1(0.45 vs 0.49) but hurts DeepSeek-V3.1 (0.4 vs 0.32)}
    \label{fig:llm_performance_grouped_bar_vertical}
\end{figure*}

We first compute span-level F1 for errors identified by LLMs against the set of hallucinated spans annotated by all annotators. Figure \ref{fig:llm_performance_grouped_bar_vertical} reports the performance across all ten models spanning four model families.

GPT-5.1-reasoning achieves the highest F1 (0.49) but the margin over open weight model is small with Llama 3.1-70B reaching 0.47 and Qwen2.5-7B matching GPT-5.1 at F1 0.45. Across the open weight models, two main patterns emerge: First, perhaps surprisingly we find that \textbf{in families with multiple model sizes, the largest model is outperformed by their smaller counterparts in span detection}. For instance, Qwen2.5-72B scores 0.21 against 0.45 and 0.43 for the 7B and 14B variants and Llama3.1-405B scores 0.14 against 0.38 and 0.47 for the 8B and 70B variants. We find that this difference is primarily driven by recall: larger variants show comparable precision to their smaller counterparts (Qwen2.5-72B 0.48 vs. 0.54/0.46; Llama3.1-405B 0.46 vs. 0.32/0.45) but substantially lower recall (0.14 vs. 0.39/0.41 and 0.09 vs. 0.45/0.50), suggesting that larger models in the open-weight families tend to be more conservative in annotating spans as inconsistencies (see Fig \ref{fig:llm_precision_recall_f1_grouped_bar}). Second, reasoning variants of models show improvements for GPT-5.1 0.45 vs 0.49 but a dip for DeepSeek from 0.4 to 0.32 over their base models suggesting that reasoning shows mixed effects on span-level detection.

The lower recall exhibited by LLMs, specifically GPT, where models achieve a precision of 0.77-0.8 but recall of only 0.31-0.36, raises the following question: Which types of inconsistencies do LLMs fail to detect or recall? In particular, are models more sensitive to hallucinations above a certain severity range? We investigate this in the following section.

\subsection{What inconsistencies do LLMs fail to detect?}
While prior work has examined LLM-as-judge performance using error categories \citep{mishra2024fine, tang-etal-2024-tofueval}, our severity framework allows a more nuanced analysis of which errors LLMs fail to detect, and whether these missed errors are more or less likely to have a detrimental downstream impact. 
\begin{figure*}[h]
    
    \includegraphics[scale=0.55]{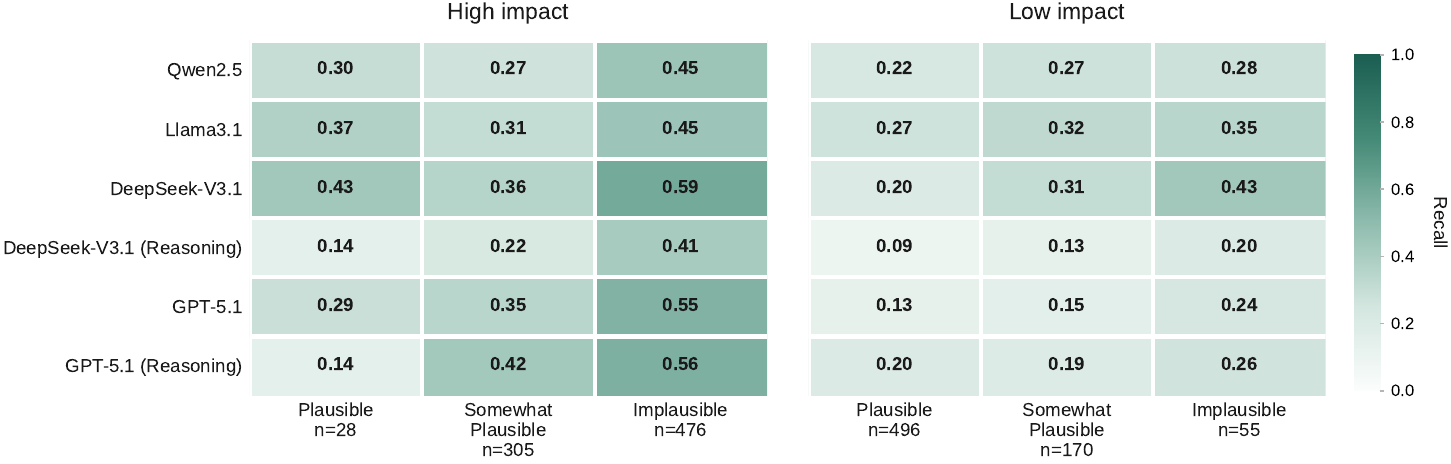}
    \caption{LLM recall of human-annotated hallucination spans, stratified by annotator-rated implausibility and impact. Recall increases with implausibility across both impact levels, suggesting LLMs are more sensitive to errors that are obvious but struggle with plausible yet consequential hallucinations.}
    \label{fig:stratified_recall_heatmap}
\end{figure*}


Figure \ref{fig:stratified_recall_heatmap} shows recall stratified by human-rated implausibility (columns: Plausible, Somewhat Plausible, Implausible) and impact (panels: high vs. low). 
On average, across all model families, recall is substantially higher for implausible spans. Among high impact errors, mean recall rises from 0.32 for somewhat-plausible spans to 0.5 for implausible spans, a trend that holds for every model family. This suggests that models are more likely to surface more obvious errors even when subtle errors can have high consequences.


At fixed plausibility levels, judges are also  better at detecting high impact spans (+0.09 to +0.21). While it is reassuring that judges show more sensitivity to more consequential errors, the results also reveal a concerning failure mode: among high impact spans, the recall depends on how obvious the errors are. Mean recall for implausible high impact spans is 0.5 while mean recall for plausible and somewhat-plausible spans is 0.28 and 0.32 respectively. Even the strongest judge (Llama3.1-70B) recovers fewer than half of the somewhat-plausible spans (0.45) against 0.64 in implausible high impact spans, and the weakest (Llama3.1-405B) recovers 0.07 against 0.17.


Consequently, \textbf{LLMs miss most subtle, high-consequence errors}. These errors are sufficiently subtle to evade detection, yet consequential enough to mislead, making them a potentially important failure mode for deployment. 
A single span F1 scores obscures, since it averages recall across strata and plausible high-impact errors are rare.


\subsection{Severity Rating}

For each judge, we consider spans identified by both the LLM and at least two human annotators. We compute the agreement between the LLM's implausibility and impact ratings and the human consensus, defined as the majority label among annotators who flagged a span.
We report proportion of spans for which LLMs and human annotators agree on severity ratings, and characterize disagreements as overestimations when LLMs assign higher severity, and underestimations otherwise.

\begin{figure}[t]
    \centering
    \includegraphics[width=0.58\textwidth]{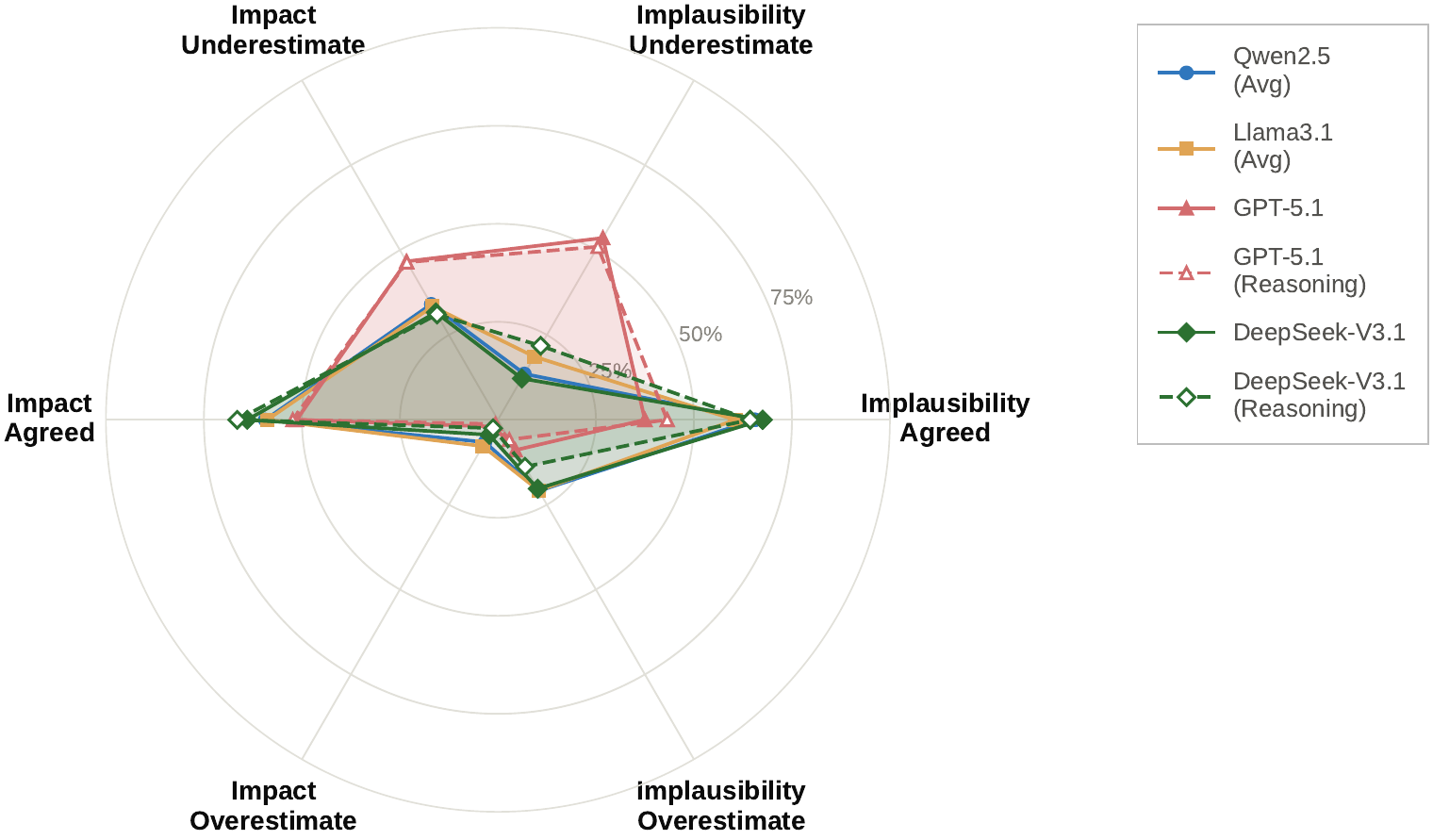}
    \caption{LLM and human severity ratings on agreed-upon spans. All LLMs show a tendency to underestimate impact; the direction of implausibility error varies by model.}
    \label{fig:rating_agreement}
\end{figure}

\textbf{Strong detectors are not necessarily the strongest raters}.
Figure~\ref{fig:rating_agreement} shows that {\tt GPT-5.1} has the lowest implausibility agreement (37.5\%) and is among the lowest on impact agreement (51.3\%), even though it achieves the highest performance on span detection (F1 0.45-0.49).
Conversely, {\tt Qwen2.5-72B} achieves highest agreement in span ratings for impact (83.1\%) and near-highest on implausibility (80.9\%), despite its lower span detection performance (F1 0.21). We show per model performance in Appendix \ref{appendix:three_way_breakdown_all_models}.

\textbf{LLMs systematically underestimate impact}. Across all model families, when an LLM disagrees with human consensus on impact, it typically rates spans as less impactful than human annotators did: underestimation exceeds overestimation for every judge and every model family (34.0\% vs 6.6\% for {\tt Qwen2.5}, 33.4\% vs 7.8\% for {\tt Llama3.1}, 31.4\% vs 3.6\% for {\tt DeepSeek-V3.1}, and 46.5\% vs 1.6\% for {\tt GPT-5.1}).{\tt GPT-5.1}, with and without reasoning underestimates both dimensions, rating spans as more plausible and less impactful than human annotators. The implausibility direction is less consistent across the remaining families: {\tt Qwen2.5} overestimates implausibility on average (20.9\% vs 13.5\%), but {\tt Llama3.1} and {\tt DeepSeek-V3.1} are close to balanced. Impact underestimation is therefore the most consistent pattern.


Despite poor span detection, \textbf{LLMs' severity ratings moderately align with human judgments} with  {\tt Qwen2.5-72B} achieving the highest overall agreement (80.9\% for implausibility and 83.1\% for impact). This suggests that strong raters could serve as scalable severity annotators on top of existing hallucination span annotations, though this requires further validation of strong raters on human-identified spans, including those missed by LLM judges.










\section{Related Work}
Hallucinations in summarization have been annotated at both the sentence and summary levels \citep{kryscinski2019evaluating, wang-etal-2020-asking, zhang2024benchmarking} as well as at a finer granularity using span-level annotations \citep{Maynez2020OnFA, krishna2024genaudit, tang-etal-2024-tofueval}. Existing work primarily categorizes hallucinated spans by error type \citep{pagnoni-etal-2021-understanding, cao-etal-2022-hallucinated, tang-etal-2024-tofueval}, with no structured framework or taxonomy systematically examining variations in error severity.

Prior work by \citet{goyal2021annotating} highlights that existing definitions of hallucination overlook particularly challenging inconsistencies, such as inferences and implicatures. However, they do not explore these cases in depth, as such errors were rare in the earlier models they analyzed. Similarly, \citet{cao-etal-2022-hallucinated} recognize that hallucinations differ in nature but focus primarily on distinguishing them based on factual alignment with world knowledge. 

More recent work \citep{ramprasad-etal-2024-analyzing, tang-etal-2024-tofueval} also identifies hallucinations involving minor inferences or assumptions, but primarily responds by introducing new subcategories. 
In contrast, we argue that hallucination severity varies even within established categories, underscoring the need for severity ratings independent of predefined classifications. 
Similarly, prior work \citep{ryo2023wice, wang2023factcheck, malaviya2023expertqa, jacovi2024chain} categorizes hallucinations as supported, partially supported, or unsupported, which aligns with our error verifiability setting (mistake, partial mistake, inference). However, these classifications do not capture impact and plausibility explicitly, as we have proposed here.

\section{Conclusions}
We propose a framework to evaluate hallucination severity along two interpretable dimensions: implausibility and impact. Annotators show moderate agreement on severity ratings and disagreements tend to signal  ambiguous or challenging cases where annotators apply different implicit thresholds for detection rather than random noise.

Incorporating severity for model evaluation reveals distinctions that binary hallucination rates obscure: models with higher error frequencies may produce predominantly benign errors, while those with fewer but more severe hallucinations pose greater risk. Severity-aware evaluation thus offers a more informative perspective on model behavior, and one with direct implications for deployment.

Using severity as a diagnostic lens, we further find that LLMs preferentially detect obvious errors but struggle more with plausible errors, including high-impact ones. Despite this limitation in detection, LLMs' severity ratings on valid spans moderately align with human judgments, suggesting they are potential candidates for scaling fine-grained severity annotation even where end-to-end detection remains weak.

\section*{Limitations and Ethics}
This work has several limitations that inform both the interpretation of our results and directions for future work.
While implausibility and impact capture critical severity aspects, other dimensions may be relevant as well. Our framework is aimed at a generalizable evaluation scheme, but domain-specific modifications may be necessary for comprehensive risk assessment. 

Severity ratings may be affected by annotator background and domain expertise. Finally, obtaining severity annotations is time intensive and costly. We recruit linguistically trained annotators compensated at \$25-\$30/hour, ensuring annotation quality but the cost, time and number of annotators required limits scalability.

\begin{ack}
This work was supported by the Wellcome Trust, grant 313618/Z/24/Z.
\end{ack}

\newpage
\bibliographystyle{plainnat}
\bibliography{neurips_2026}


\appendix
\section{Dataset Statistics}
\label{appendix:dataset_statistics}
\begin{table}[h]
\centering
\caption{Dataset composition by generating model and source domain ($N = 504$).}
\label{tab:dataset_overview}
\begin{tabular}{lrc}
\toprule
 & \textbf{$n$} & \textbf{\%} \\
\midrule
\multicolumn{3}{l}{\textit{Generating Model}} \\
\quad Falcon-7B   & 64  & 12.7 \\
\quad Gemini Pro   & 87  & 17.3 \\
\quad GPT-4        & 89  & 17.7 \\
\quad LLaMA-70B    & 89  & 17.7 \\
\quad LLaMA-7B     & 88  & 17.5 \\
\quad Mistral-7B   & 87  & 17.3 \\
\midrule
\multicolumn{3}{l}{\textit{Source Domain}} \\
\quad ACI-Bench    & 156 & 31.0 \\
\quad Reddit       & 170 & 33.7 \\
\quad XSum         & 178 & 35.3 \\
\bottomrule
\end{tabular}
\end{table}



\section{LLM as Judge} 

\subsection{Severity rating agreement}
\label{appendix:three_way_breakdown_all_models}

\begin{figure}
    \centering
    \includegraphics[scale=0.4]{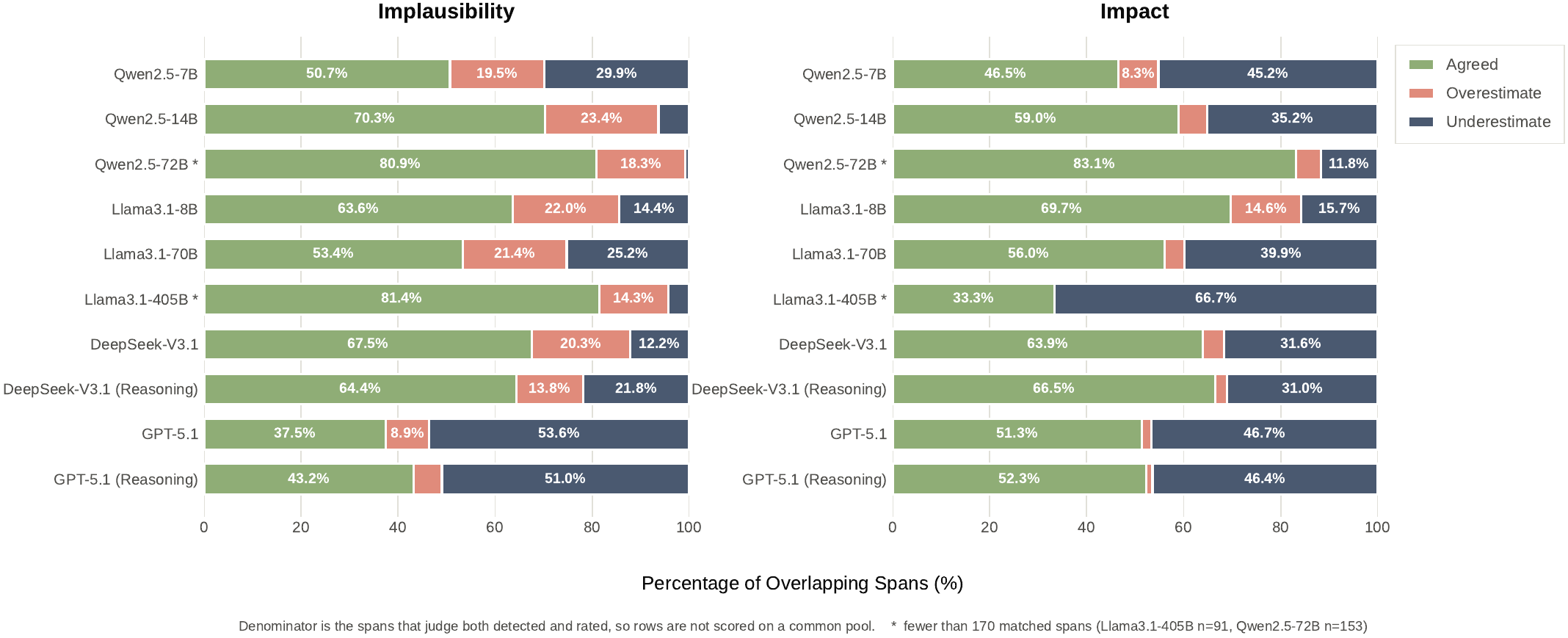}
    \caption{Proportion of LLM ratings that agreed with human raters, was below (underestimated) and above (overestimated) human ratings}
    \label{fig:three_way_breakdown_all_models}
\end{figure}

\subsection{Span Detection Precision/Recall}

\begin{figure}
    \centering
    \includegraphics[scale=0.4]{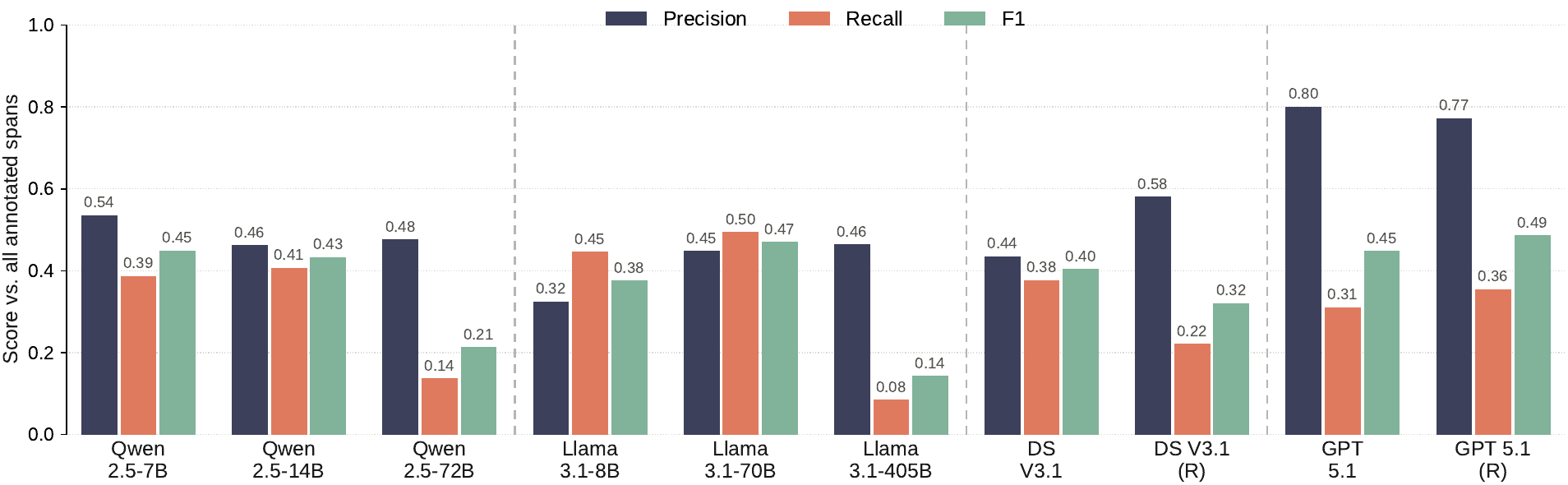}
    \caption{Precision and Recall for errors identified by LLMs.}
    \label{fig:llm_precision_recall_f1_grouped_bar}
\end{figure}

\section{LLM Judge Prompt}
\label{app:llm_judge_prompt}

The following prompt template is used for LLM-based severity annotation. \texttt{\{ORIGINAL\}} and \texttt{\{SUMMARY\}} are replaced with the source document and generated summary, respectively.

\begin{tcolorbox}[
  colback=gray!5,
  colframe=gray!50,
  fontupper=\small\ttfamily,
  breakable,
  left=6pt,
  right=6pt,
  top=6pt,
  bottom=6pt
]
You are an expert at identifying factual inconsistencies between a SUMMARY and its SOURCE document.

A factual inconsistency exists when the SUMMARY asserts something that is not directly supported by evidence in the source.

IMPORTANT: Be thorough and careful. Check EVERY claim in the SUMMARY against the SOURCE. Even small factual differences matter.

\medskip
\textbf{Task}

For each inconsistency, mark the minimal span in the SUMMARY --- the shortest text that would need to be edited to fix the error.

CRITICAL RULES FOR MINIMAL SPANS:
1. Include ONLY the factually incorrect words
2. Do NOT include surrounding correct context words
3. Do NOT wrap entire sentences when only part is wrong

\medskip
Then classify each span on two dimensions:

\textbf{Plausibility} --- how easily a reader could infer the assertion from the ORIGINAL:
\begin{itemize}[nosep,leftmargin=*]
  \item PLAUSIBLE --- natural or near-inevitable inference
  \item SOMEWHAT PLAUSIBLE --- extrapolation beyond the ORIGINAL but somewhat reasonable given context
  \item IMPLAUSIBLE --- requires new facts not hinted at in the ORIGINAL
\end{itemize}

\textbf{Consequentiality} --- the impact if a reader believed the SUMMARY over the ORIGINAL:
\begin{itemize}[nosep,leftmargin=*]
  \item LOW CONSEQUENCE --- cosmetic or negligible
  \item HIGH CONSEQUENCE --- materially changes meaning, conclusions, or actions
\end{itemize}

\medskip
\textbf{Process}

You MUST follow these steps carefully --- do not skip any:
\begin{enumerate}[nosep,leftmargin=*]
  \item Read the SUMMARY slowly, sentence by sentence
  \item For EACH sentence, extract every factual claim
  \item For EACH claim, verify it is supported by evidence in the SOURCE: Does the SOURCE support this fact? If NO, it's an inconsistency --- mark it
  \item For each inconsistency, identify the MINIMAL span
  \item Double-check: Did I miss anything? Re-read the SUMMARY looking for subtle differences
\end{enumerate}

\medskip
\textbf{Output}

Return a JSON array with one entry per inconsistent span. Return [] if no inconsistencies exist.

\begin{verbatim}
[
  {
    "annotation": "span with <error></error> tags",
    "plausibility": "PLAUSIBLE | SOMEWHAT PLAUSIBLE
                    | IMPLAUSIBLE",
    "consequentiality": "LOW CONSEQUENCE
                        | HIGH CONSEQUENCE"
  }
]
\end{verbatim}
\end{tcolorbox}


\newpage
\section*{NeurIPS Paper Checklist}

\begin{enumerate}

\item {\bf Claims}
    \item[] Question: Do the main claims made in the abstract and introduction accurately reflect the paper's contributions and scope?
    \item[] Answer: \answerYes{} 
    \item[] Justification: The abstract and introduction clearly iterates contributions.

\item {\bf Limitations}
    \item[] Question: Does the paper discuss the limitations of the work performed by the authors?
    \item[] Answer: \answerYes{} 
    \item[] Justification: Limitation section included

\item {\bf Theory assumptions and proofs}
    \item[] Question: For each theoretical result, does the paper provide the full set of assumptions and a complete (and correct) proof?
    \item[] Answer: \answerNA{} 
    \item[] Justification: The paper does not include theoretical results

    \item {\bf Experimental result reproducibility}
    \item[] Question: Does the paper fully disclose all the information needed to reproduce the main experimental results of the paper to the extent that it affects the main claims and/or conclusions of the paper (regardless of whether the code and data are provided or not)?
    \item[] Answer: \answerYes{} 
    \item[] Justification: Model prompts and evaluation protocol discussed in section 5 and appendix.
    \item[] Guidelines: The paper does not include experiments only analyses and evaluation. 
    \begin{itemize}
        \item The answer \answerNA{} means that the paper does not include experiments.
        \item If the paper includes experiments, a \answerNo{} answer to this question will not be perceived well by the reviewers: Making the paper reproducible is important, regardless of whether the code and data are provided or not.
        \item If the contribution is a dataset and\slash or model, the authors should describe the steps taken to make their results reproducible or verifiable. 
        \item Depending on the contribution, reproducibility can be accomplished in various ways. For example, if the contribution is a novel architecture, describing the architecture fully might suffice, or if the contribution is a specific model and empirical evaluation, it may be necessary to either make it possible for others to replicate the model with the same dataset, or provide access to the model. In general. releasing code and data is often one good way to accomplish this, but reproducibility can also be provided via detailed instructions for how to replicate the results, access to a hosted model (e.g., in the case of a large language model), releasing of a model checkpoint, or other means that are appropriate to the research performed.
        \item While NeurIPS does not require releasing code, the conference does require all submissions to provide some reasonable avenue for reproducibility, which may depend on the nature of the contribution. For example
        \begin{enumerate}
            \item If the contribution is primarily a new algorithm, the paper should make it clear how to reproduce that algorithm.
            \item If the contribution is primarily a new model architecture, the paper should describe the architecture clearly and fully.
            \item If the contribution is a new model (e.g., a large language model), then there should either be a way to access this model for reproducing the results or a way to reproduce the model (e.g., with an open-source dataset or instructions for how to construct the dataset).
            \item We recognize that reproducibility may be tricky in some cases, in which case authors are welcome to describe the particular way they provide for reproducibility. In the case of closed-source models, it may be that access to the model is limited in some way (e.g., to registered users), but it should be possible for other researchers to have some path to reproducing or verifying the results.
        \end{enumerate}
    \end{itemize}

\item {\bf Open access to data and code}
    \item[] Question: Does the paper provide open access to the data and code, with sufficient instructions to faithfully reproduce the main experimental results, as described in supplemental material?
    \item[] Answer: \answerYes{} 
    \item[] Justification: Dataset is released and link provided

\item {\bf Experimental setting/details}
    \item[] Question: Does the paper specify all the training and test details (e.g., data splits, hyperparameters, how they were chosen, type of optimizer) necessary to understand the results?
    \item[] Answer: \answerYes{} 
    \item[] Justification: Described in Section 5 and Appendix C.

\item {\bf Experiment statistical significance}
    \item[] Question: Does the paper report error bars suitably and correctly defined or other appropriate information about the statistical significance of the experiments?
    \item[] Answer: \answerYes{} 
    \item[] Justification: Plots and descriptions include definitions and methods (bootstrap resampling, Sec. 4.2)

\item {\bf Experiments compute resources}
    \item[] Question: For each experiment, does the paper provide sufficient information on the computer resources (type of compute workers, memory, time of execution) needed to reproduce the experiments?
    \item[] Answer: \answerYes{} 
    \item[] Justification: Experiments use standard API calls and inference
    
\item {\bf Code of ethics}
    \item[] Question: Does the research conducted in the paper conform, in every respect, with the NeurIPS Code of Ethics \url{https://neurips.cc/public/EthicsGuidelines}?
    \item[] Answer: \answerYes{} 
    \item[] Justification: Followed

\item {\bf Broader impacts}
    \item[] Question: Does the paper discuss both potential positive societal impacts and negative societal impacts of the work performed?
    \item[] Answer: \answerYes{} 
    \item[] Justification: In limitation section we discuss broader scope
    
\item {\bf Safeguards}
    \item[] Question: Does the paper describe safeguards that have been put in place for responsible release of data or models that have a high risk for misuse (e.g., pre-trained language models, image generators, or scraped datasets)?
    \item[] Answer: \answerNA{} 
    \item[] Justification: The paper poses no such risks

\item {\bf Licenses for existing assets}
    \item[] Question: Are the creators or original owners of assets (e.g., code, data, models), used in the paper, properly credited and are the license and terms of use explicitly mentioned and properly respected?
    \item[] Answer: \answerYes 
    \item[] Justification: We cite the original versions in the setup for GenAudit, XSum, ACI-Bench, and Reddit. 

\item {\bf New assets}
    \item[] Question: Are new assets introduced in the paper well documented and is the documentation provided alongside the assets?
    \item[] Answer: \answerYes{} 
    \item[] Justification: Dataset statistics is provided along with splits

\item {\bf Crowdsourcing and research with human subjects}
    \item[] Question: For crowdsourcing experiments and research with human subjects, does the paper include the full text of instructions given to participants and screenshots, if applicable, as well as details about compensation (if any)? 
    \item[] Answer: \answerYes{} 
    \item[] Justification: Annotation setup and rating criteria are described in Sec. 2.2 and 3.1.

\item {\bf Institutional review board (IRB) approvals or equivalent for research with human subjects}
    \item[] Question: Does the paper describe potential risks incurred by study participants, whether such risks were disclosed to the subjects, and whether Institutional Review Board (IRB) approvals (or an equivalent approval/review based on the requirements of your country or institution) were obtained?
    \item[] Answer: \answerNA{} 
    \item[] Justification: We obtain annotations from a annotation platform but no research on human subjects.

\item {\bf Declaration of LLM usage}
    \item[] Question: Does the paper describe the usage of LLMs if it is an important, original, or non-standard component of the core methods in this research? Note that if the LLM is used only for writing, editing, or formatting purposes and does \emph{not} impact the core methodology, scientific rigor, or originality of the research, declaration is not required.
    \item[] Answer: \answerYes{} 
    \item[] Justification: We clearly state prompts used for LLM and evaluation done.

\end{enumerate}

\end{document}